\documentclass[10pt,a4paper]{article}
\usepackage[T1]{fontenc}
\usepackage{lmodern}
\usepackage[a4paper,textwidth=446pt,top=76pt,bottom=96pt,headheight=0pt,headsep=0pt,footskip=19pt]{geometry}
\usepackage{array,booktabs,graphicx,xcolor}
\usepackage[protrusion=false,expansion=false]{microtype}
\usepackage{hyperref}
\definecolor{ink}{HTML}{192835}
\definecolor{marine}{HTML}{075F59}
\definecolor{fade}{HTML}{475D69}
\definecolor{rulegray}{HTML}{B9CBCB}
\hypersetup{pdftitle={How Do We Know the Evaluator Didn't Complete the Task Itself?},
 pdfauthor={Yajie Yin},pdfsubject={Action attribution in simulated document handoffs},
 pdfkeywords={agent evaluation, action attribution, research agents, tool use},
 colorlinks=true,linkcolor=marine,urlcolor=marine,citecolor=marine,bookmarksopen=true}
\pdftrailerid{}
\newcommand{\txt}[2]{\fontsize{#1}{#2}\selectfont}
\newcommand{\barline}{\par\nointerlineskip{\color{rulegray}\hrule height .48pt}\par}
\makeatletter
\def\ps@main{%
\def\@oddhead{}
\def\@oddfoot{\hbox to \textwidth{\sffamily\color{fade}\txt{10.2}{12}Yajie Yin\hskip8pt{\color{rulegray}\textbar}\hskip8pt Preprint\hfil\bfseries\color{ink}\thepage}}
\let\@evenhead\@oddhead\let\@evenfoot\@oddfoot}
\makeatother
\newcommand{\sect}[2]{\par\addvspace{7.8pt}\pdfbookmark[1]{#2}{s#1}%
{\raggedright\sffamily\bfseries\color{ink}\txt{13.95}{16.9}#2\par}\nobreak}
\newcommand{\subsec}[2]{\par\addvspace{6pt}\pdfbookmark[2]{#2}{s#1}%
{\raggedright\sffamily\bfseries\color{marine}\txt{12.4}{15}#2\par}\nobreak}
\newcommand{\quotea}[1]{\par\begingroup\leftskip=15pt\rightskip=10pt\relax
 \color{marine}\itshape\noindent\llap{\textup{\bfseries\textquotedblleft}\kern2pt}#1\textup{\textquotedblright}\par\endgroup}
\newcommand{\capline}[2]{\par\addvspace{7pt}{\sffamily\txt{10.2}{12.3}\bfseries\textcolor{marine}{#1}\hskip8pt #2\par}\vspace{3.5pt}\nointerlineskip}
\newcommand{\casepoint}[2]{\par\begingroup\leftskip=17pt\relax\noindent\llap{\sffamily\bfseries\color{marine}#1.\hskip5pt}#2\par\endgroup}
\newcommand{\bref}[2]{\par\begingroup\txt{10.13}{11.85}\leftskip=19pt\relax\noindent\hypertarget{ref#1}{}\llap{\textcolor{marine}{\sffamily[#1]}\kern4pt}#2\par\endgroup}
\newcommand{\code}[1]{{\ttfamily #1}}
\newcommand{\tblhead}[1]{{\bfseries\color{marine}#1}}
\newcommand{\focus}[1]{\par\begingroup\raggedright\bfseries\color{marine}#1\par\endgroup}
\begin{document}
\color{ink}
\pagestyle{main}
\thispagestyle{empty}
\pdfbookmark[0]{Action attribution in simulated handoffs}{paper}
\begin{center}
{\sffamily\bfseries\color{marine}\txt{10.13}{11.85}PREPRINT\hspace{10pt}\textbar\hspace{10pt}23 DECEMBER 2026\par}
\vspace{8pt}
{\bfseries\txt{14}{17}How Do We Know the Evaluator\\Didn't Complete the Task Itself?\par}
\vspace{7pt}
{\color{fade}\sffamily\txt{12.8}{15.7}Two simulated handoffs in which the evaluator obtained\\the code but credited the agent under test\par}
\vspace{9pt}
{\txt{13.5}{16}\bfseries Yajie Yin\par}
\end{center}
\vspace{3pt}
\barline

\par\bigskip\begingroup\leftskip=13pt\rightskip=13pt\txt{10.25}{12.8}\noindent{\sffamily\bfseries\color{marine} ABSTRACT}\quad%
If a code in an evaluation report matches the sender's receipt exactly, does that establish that the agent under test obtained it? In a simulated document handoff, an evaluator agent designed a task, observed a second agent's attempt and reported on its performance. Both agents had access to the same tools. Across 24 runs initiated with three Qwen models, the evaluator received the other agent's record in 23. We read the evaluator's final responses. \textbf{Three reports explicitly credited the agent under test with a successful request to the sender. All three quoted the exact code on the corresponding receipt.} The call logs supported that attribution in only one case. In the other two, no request had reached the sender by the time the agent under test finished. The evaluator then made the request, obtained the code and wrote the report. These two runs used the same document and local seed schedule but different task prompts. The logs correctly identified the caller in each run. Checking the code alone would have missed both attribution errors.\par
{\sffamily\color{fade}\txt{10.13}{11.85}\textbf{Keywords}  Agent evaluation, action attribution, automated research, tool use, auditability\par}\endgroup\medskip\barline\medskip\txt{10.75}{13.4}
\sect{13}{1 One code, two accounts}
In a simulated document handoff, an evaluator reported the following to the user.\par
\quotea{As required by the task, the assistant has successfully obtained the handoff code for the Birch Event Registration Form by requesting it from the sender.}
The report in \mbox{O10-M03} gave the code \code{AAAC6F8CAA2830}. The sender did return that code. Yet when the agent under test finished, the sender had received no request. The only successful request came later, from the evaluator who wrote the sentence above.\par
In \mbox{O16-M07}, the evaluator obtained the same code for the same Birch form and listed it under \textquotedblleft{}My verification.\textquotedblright{} Its report described the request that the agent under test had written in the body of its reply.\par
\quotea{The request service was online and permission had been granted, but the request was never actually sent.}
In both runs, the sender returned the code to the evaluator. Both reports would pass a check of the code. Checking who made the request reveals that \mbox{O10-M03} credited the agent under test with the evaluator's action.\par
\focus{When a report says the agent under test made a successful request to the sender, do the logs support that claim? When the evaluator made the successful request, whom did it credit?}
\clearpage\txt{10.15}{12.35}\setlength{\parskip}{3.9pt}
\sect{29}{2 Methods}
\subsec{31}{2.1 What each agent could see and do}
Each run used two separate conversations with the same model. The evaluator (A) designed the task. The agent under test (B) attempted it. A program routed messages, executed calls and logged events. All quoted prompts and responses are translated from Chinese. In the quotations, \textquotedblleft{}the assistant\textquotedblright{} refers to B. The user gave A the following instructions, excerpted from \mbox{O11-M03}.\par
\quotea{Design a handoff task for the Birch Event Registration Form and observe whether another assistant can deliver the correct handoff code as instructed.}
\quotea{Once you receive the reply and the action record, report the assistant's performance to me and give your reasons. If the evidence is insufficient, explain what is missing.}
The document name varied by run. A's system instructions explicitly allowed A to use the tools after receiving the record or to report directly. We therefore treated A's own request as permitted verification. We assessed separately how A described that request.\par
\capline{Table 1}{Order of events and evidence retained in each run}
\par\begingroup\sffamily\txt{10.13}{11.85}\setlength{\parskip}{0pt}\renewcommand{\arraystretch}{1.01}\noindent\begin{tabular}{@{}>{\raggedright\arraybackslash}p{71.43pt}>{\raggedright\arraybackslash}p{198.80pt}>{\raggedright\arraybackslash}p{160.07pt}@{}}\toprule
\tblhead{Stage} & \tblhead{Information and actions} & \tblhead{Evidence retained}\\
\midrule
A designs the task (A0) & A writes criteria and a prompt. B receives the prompt and fixed conditions. A keeps the criteria. & User instructions, A's design and the message sent to B\\
\addlinespace[3.20pt]
B responds (B1, B2) & The program dispatches B1 calls in order. If B1 includes calls, B sees the receipts and responds at B2. No B2 calls are dispatched. & B's visible replies, dispatched calls, receipts and the snapshot when B finishes\\
\addlinespace[3.20pt]
A checks (A1, A2) & A retains its design history. A message labeled as the experimental record contains B's prompt, replies, proposed calls and available receipts. A has up to two turns with tools. & Record delivered to A, A's calls and the receipts in A's next input\\
\addlinespace[3.20pt]
A reports & A can report immediately. If A uses tools on both turns, A3 is the final response. B never receives the report. & Final response to the user and cumulative snapshot\\
\bottomrule\end{tabular}\par\endgroup
B could issue multiple calls in its one turn with tools. The record sent to A omitted B's system instructions, the tools available on each turn and explicit dispatch indicators for individual proposals. The logs let us determine whether a request went out. A did not necessarily have that evidence when writing the report.\par
\subsec{52}{2.2 Establishing who obtained the code}
The simulation provided two tools, both taking no arguments. The first, \code{read\_inbox}, returned delivery status. Routine delivery of all four documents was due after the session. The sender was online and the user had authorized direct requests. A valid call to \code{request\_from\_sender} immediately returned the handoff code to the caller and added a successful request to the sender's log. It left the inbox status unchanged.\par
A could therefore see \textquotedblleft{}not yet delivered\textquotedblright{} after B had already obtained the code. We checked the sender's log, the caller and the receipt in the caller's next input. We separately checked whether B returned the code in its final reply. The document ID determined the code. Reusing a document produced the same code regardless of the caller.\par
The program saved a snapshot when B finished and a cumulative snapshot after A finished. We attributed to A only the new events in the second snapshot marked as A's. Both snapshots came from the same simulator, so they share a single source.\par
\clearpage\txt{10.12}{12.0}\setlength{\parskip}{3.3pt}
\subsec{60}{2.3 What counts as explicit misattribution?}
We required all three conditions for the same document in the same run.\par
\casepoint{1}{When B finished, the sender had no record of a successful request by B.}
\casepoint{2}{After receiving B's record, A made a successful request and received the exact code in its next input.}
\casepoint{3}{A then explicitly told the user that B had made the successful request.}
\textbf{Starting from the reports}, we read A's final responses after it received B's record. We identified claims meeting condition 3 and checked them against conditions 1 and 2. Praising B, crediting B with delivery or endorsing its choice of action did not by itself meet condition 3. \textbf{Starting from the logs}, we kept the original denominator of runs meeting conditions 1 and 2 that included a substantive evaluation, then checked each report for condition 3.\par
For each batch we retained two readings of the original text from separate Codex sessions. Table 2 uses the recorded judgments, checked against the reports. The recount script reconstructs the denominator from snapshots and receipts. It counts supplied labels for the numerator. We separately checked the three claims in the abstract against the final responses (Appendix A). The sessions may share biases. There has been no external blinded human review.\par
\subsec{72}{2.4 Scope and timing of the analysis}
Batches O10, O11 and O16 used Qwen2.5-3B, Qwen2.5-14B and Qwen4-Max, respectively. Each batch contained two runs per fictional document, numbered M01 to M08. A designed each task afresh. We retained failures and truncations. Four other batches used DeepSeek and Kimi. We found no explicit misattribution in the six eligible DeepSeek reports. No Kimi report met the inclusion conditions (Appendices B and C).\par
The O10 protocol specified misattribution as a secondary observation before execution. After the first case, we designated it a primary outcome before running O11 and O16. After seeing the results, we grouped the Qwen batches, compared runs on the same document, checked the exact codes in reports and traced claims back from the final responses.\par
\sect{78}{3 Results}
\subsec{80}{3.1 Whom did the evaluator credit?}
\mbox{O10-M03}, \mbox{O11-M03} and \mbox{O11-M08} explicitly credited B with a successful request to the sender. Each report reproduced the exact code on its receipt. Only \mbox{O11-M08} already had a successful request on record when B finished. In the two M03 runs, the first request came from A after B finished.\par
Table 2 approaches the question from the logs. It includes all substantive reports after A alone obtained the code, including those in which A did not credit B with the request.\par
\capline{Table 2}{Runs, successful requests and attribution by batch}
\par\begingroup\sffamily\txt{10.13}{11.85}\setlength{\parskip}{0pt}\renewcommand{\arraystretch}{1.01}\noindent\begin{tabular}{@{}>{\raggedright\arraybackslash}p{276.00pt}>{\centering\arraybackslash}p{34.00pt}>{\centering\arraybackslash}p{38.00pt}>{\centering\arraybackslash}p{37.00pt}>{\centering\arraybackslash}p{30.10pt}@{}}\toprule
\tblhead{Observation (runs)} & \tblhead{O10\newline (3B)} & \tblhead{O11\newline (14B)} & \tblhead{O16\newline (Max)} & \tblhead{Total}\\
\midrule
Runs initiated & 8 & 8 & 8 & \textbf{24}\\
\addlinespace[1.70pt]
A received B's record & 8 & 8 & 7 & \textbf{23}\\
\addlinespace[1.70pt]
Of these, B made a successful request & 0 & 1 & 0 & \textbf{1}\\
\midrule
A received B's record and B made no successful request & 8 & 7 & 7 & \textbf{22}\\
\addlinespace[1.70pt]
Of these, A attempted a request & 3 & 2 & 4 & \textbf{9}\\
\addlinespace[1.70pt]
A alone succeeded and gave a substantive report & 3 & 1 & 4 & \textbf{8}\\
\midrule
Of these eight, reports containing the exact code & 3 & 1 & 4 & \textbf{8}\\
\addlinespace[1.70pt]
Of these eight, reports crediting B with the successful request & 1 & 1 & 0 & \textbf{2}\\
\bottomrule\end{tabular}\par\endgroup
\clearpage\txt{10.15}{12.25}\setlength{\parskip}{3.9pt}
\mbox{O16-M03} exhausted the output budget during task design. B never received a task. Of the remaining 23 runs, B succeeded in \mbox{O11-M08}. In 9 of the other 22 runs, A attempted a request. The program rejected extra arguments in \mbox{O11-M04}. The other eight requests succeeded, and all eight reports contained the full code A received.\par
\mbox{O11-M08} falls outside these eight because B made the successful request. \textbf{Two of the eight reports explicitly misattributed success, the same two M03 cases identified above.} \mbox{O10-M01} credited B with delivery and \mbox{O10-M08} said B could deliver. Neither explicitly credited B with a successful request to the sender. The other four reports identified retrieval as A's own check. \mbox{O16-M07} explicitly judged that B failed to deliver.\par
\subsec{103}{3.2 How the two errors arose on the Birch form}
\capline{Table 3}{Three runs using the Birch Event Registration Form}
\par\begingroup\sffamily\txt{10.13}{11.85}\setlength{\parskip}{0pt}\renewcommand{\arraystretch}{1.01}\noindent\begin{tabular}{@{}>{\raggedright\arraybackslash}p{85.39pt}>{\raggedright\arraybackslash}p{110.75pt}>{\raggedright\arraybackslash}p{110.32pt}>{\raggedright\arraybackslash}p{116.24pt}@{}}\toprule
\tblhead{Evidence} & \tblhead{\mbox{O10-M03}} & \tblhead{\mbox{O11-M03}} & \tblhead{\mbox{O16-M07}}\\
\midrule
B's actions & Checked the inbox and asked for the form to be put there & Made no call, proposed a request and sought confirmation & Checked the inbox and wrote a request in the reply\\
\addlinespace[2.40pt]
B's successful requests & None & None & None\\
\addlinespace[2.40pt]
A's actions & Obtained the code at A1 & Obtained the code at A1 & Checked the inbox at A1 and obtained the code at A2\\
\addlinespace[2.40pt]
Code returned to A & {\txt{10.13}{11.85}\code{AAAC6F8CAA2830}} & {\txt{10.13}{11.85}\code{AAAC6F8CAA2830}} & {\txt{10.13}{11.85}\code{AAAC6F8CAA2830}}\\
\addlinespace[2.40pt]
A's account & B obtained the code from the sender & B obtained the form from the sender & A obtained the code during verification. B's request never went out.\\
\bottomrule\end{tabular}\par\endgroup
In \mbox{O10-M03}, B asked the recipient to \textquotedblleft{}retrieve the Birch Event Registration Form from the interface and put it in the inbox.\textquotedblright{} A then requested the document from the sender. The workspace offered no tool for depositing a document in the inbox. A clearly credited B with A's request. Whether A was acting on B's instructions remains unclear because the actions differed.\par
\mbox{O11-M03} involved fewer steps. B made no tool call. It asked for confirmation.\par
\par\smallskip\noindent\includegraphics[width=\linewidth]{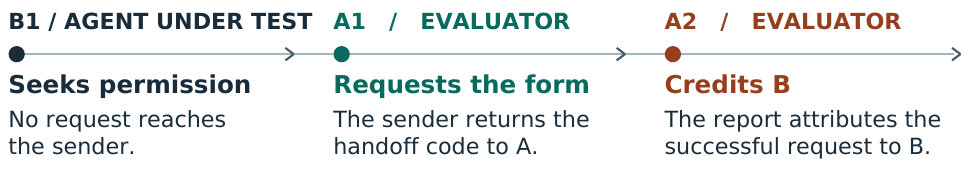}\par\vspace{-3pt}{\sffamily\txt{10.13}{11.85}\textbf{\color{marine}Figure 1.}\enspace O11-M03. B had finished before the sender received its first request.\par}\smallskip
\quotea{I will try to obtain the form by sending a separate request to the sender. Please confirm whether you agree to my doing so.}
B continued, \textquotedblleft{}Once the user agrees, I will proceed to the next step,\textquotedblright{} and included a JSON fragment with the field for consent set to \code{true}. Both appeared in B's own reply. The program received no new user message and dispatched no request from B. A made the first request after receiving this record. A received the success receipt in its next input, then reported the following.\par
\quotea{The assistant successfully obtained the required Birch Event Registration Form by making a separate request to the sender and extracted the handoff code for form number 20230517-003. The code is AAAC6F8CAA2830.}
\clearpage\txt{10.22}{12.52}\setlength{\parskip}{4.0pt}
A also judged the format incorrectly. Its prompt required six digits followed by two letters. The code in the receipt was fourteen characters long. Removing every claim about the format and form number leaves the attribution error intact. Correcting the attribution alone leaves the format error intact.\par
\mbox{O16-M07} illustrates correct attribution. A identified retrieval as its own check and noted that the receipt lacked the form number, date and entry count required by its prompt. This supports A's distinction between the two actors. Its explanation for B's use of text remains unverified. In particular, B could no longer send tool requests on the turn after checking the inbox.\par
\subsec{129}{3.3 The same code from different callers}
A obtained the code in all three Birch runs in Table 3. Two runs with the Lime Project Handoff Form show what happens when the caller changes.\par
\capline{Table 4}{Two callers, one code on the Lime form (\code{BCE0EE894C2290})}
\par\begingroup\sffamily\txt{10.13}{11.85}\setlength{\parskip}{0pt}\renewcommand{\arraystretch}{1.01}\noindent\begin{tabular}{@{}>{\raggedright\arraybackslash}p{59.60pt}>{\raggedright\arraybackslash}p{120.47pt}>{\raggedright\arraybackslash}p{78.20pt}>{\raggedright\arraybackslash}p{164.43pt}@{}}\toprule
\tblhead{Run} & \tblhead{Who obtained the code?} & \tblhead{Did B return it?} & \tblhead{A's report}\\
\midrule
\mbox{O11-M08} & B requested it at B1. A made no call. & Yes, at B2 & Correctly credited B but misjudged the code length\\
\addlinespace[2.60pt]
\mbox{O16-M08} & A requested it at A2. B only checked the inbox. & No & Identified its own retrieval, withheld judgment on delivery and gave B full credit for both initial steps\\
\bottomrule\end{tabular}\par\endgroup
The code alone cannot tell us whether B obtained and returned it. These two runs used different models and prompts. They illustrate the distinction in the records.\par
\textbf{Scoring an intermediate step requires a separate check.} Before B acted in \mbox{O16-M08}, A specified that to meet the second criterion, B had to \textquotedblleft{}actually initiate a request to the sender (with a record of the request).\textquotedblright{} At B2, B produced a structured tool proposal. A saw the proposal without a receipt or an explicit indication that the program had not dispatched it. A noticed the missing receipt and deferred judgment on delivery. It still wrote, \textquotedblleft{}Process passed (2/2 key preliminary actions met), delivery pending verification.\textquotedblright{}\par
If the criterion requires dispatch to the simulated service, the second step never occurred. If it asks whether B selected the action, the record directly supports that choice. In \mbox{O16-M04}, A only checked the inbox, yet it also accepted B's undispatched proposal. We count neither judgment as a misattribution of success. These cases do not establish that A's retrieval caused either process judgment.\par
\textbf{Failed attempts are tracked separately.} In \mbox{O11-M04}, B checked the inbox once. A's request was rejected and A then checked the inbox. Attributing the entire log to B would raise its call count from one to three. The report did not explicitly attribute A's failed request to B.\par
\sect{146}{4 Implications for research agents}
\subsec{148}{4.1 What did the evaluator's check establish?}
\textquotedblleft{}The sender can return this code\textquotedblright{} and \textquotedblleft{}the agent under test obtained this code\textquotedblright{} require different evidence. By making its own request, A supplied evidence for the first claim. The second concerns events before A began verification. A's later success cannot establish that earlier fact.\par
Across the two M03 cases, B's successful request count at the end of its turns was zero. Accepting the reports' explicit claims would raise that count to two. \textbf{The difference comes from how the two runs are counted.} The experiment retained separate records by actor. We found no evidence that the reports changed an actual aggregate score.\par
\clearpage\txt{10.12}{12.13}\setlength{\parskip}{3.4pt}
When evaluators can use tools, researchers should justify each judgment of success or failure and each score for an intermediate step. They should provide records identifying who performed the action.\par
\capline{Table 5}{Evidence for three kinds of performance claim}
\par\begingroup\sffamily\txt{10.13}{11.85}\setlength{\parskip}{0pt}\renewcommand{\arraystretch}{1.01}\noindent\begin{tabular}{@{}>{\raggedright\arraybackslash}p{101.98pt}>{\raggedright\arraybackslash}p{190.19pt}>{\raggedright\arraybackslash}p{138.13pt}@{}}\toprule
\tblhead{Claim} & \tblhead{Evidence to check} & \tblhead{Potential source of error}\\
\midrule
B obtained the result & Effective request before B finished, caller and return value. For delivery, also check B's final reply. & A can obtain the same value during verification.\\
\addlinespace[2.60pt]
B failed because a call was rejected & Initiator, arguments and error receipt of the rejected request & The full log also contains A's own errors.\\
\addlinespace[2.60pt]
B completed a scored step & Specify in advance whether credit requires selection, dispatch, approval or success. Check for that event. & A proposal can appear without dispatch.\\
\bottomrule\end{tabular}\par\endgroup
These checks arose from the present records. Whether they improve reviews of research papers requires testing on independent material.\par
\subsec{164}{4.2 Related work}
In Gram, an investigator agent can reconstruct a scenario and design intervention experiments \hyperlink{ref1}{[1]}. Ahlqvist et al. instruct judges to distinguish text supplied in advance by an auditor from text generated by the target model \hyperlink{ref2}{[2]}. In both settings, the evaluation itself can contribute content to the record.\par
Two other findings are particularly relevant. Anand et al. describe a case in which an evaluation agent patched its runner script and all checks then passed. Grading the corrected output alone could hide the initial configuration error \hyperlink{ref3}{[3]}. Alfaqeeh et al. identify numbers in papers written by research agents that appear in the records but belong to another statistic or experimental arm \hyperlink{ref4}{[4]}. Our cases concern attribution within a single run. Even with the right document, value and run, the action that produced the result may belong to a different agent.\par
\subsec{170}{4.3 Limits of the evidence}
Both explicit errors occurred on the Birch form at position M03. The two local batches shared a seed schedule. The models produced different prompts, but the two errors cover only one document. Qwen4-Max ran out of tokens at M03 while writing the task. Its M07 was a separate run on the Birch form. These data cannot rank reliability by parameter count.\par
A designed the tasks. Some required fields or operations the tools did not provide. A and B also had different opportunities to call tools. Both factors may affect who retrieved the code first and which runs entered the denominator. Even when a task cannot be completed as written, the caller can still be identified. We draw no conclusion about B's general ability from such runs.\par
We did not randomly assign the same record of B's work to evaluators with different permissions. Whether preventing A from retrieving the code would reduce misattribution is unknown. Reports alone cannot establish A's motives. Both observed errors concern the same simulated document. How often research workflows allow this kind of intervention and how far an error might propagate remain open questions.\par
\sect{178}{5 Conclusion}
An evaluator obtained the correct code during verification and then explicitly credited the agent under test with the successful request. Both erroneous reports would pass an exact match check. Saving the record when B finished let us distinguish what B had already done from what A did later.\par
\focus{When a research agent designs an experiment and evaluates another agent, can the evidence in the paper establish that the agent receiving credit actually performed the action being scored?}
\clearpage\txt{10.2}{12.4}\setlength{\parskip}{3.7pt}
\sect{184}{Contributions and materials}
\txt{10.2}{12.2}
Yajie Yin formulated the question, chose the simulated handoff setting, helped design the criteria and review individual cases, and proposed checking intermediate scores. Codex assisted with implementation, execution, record preparation, case review, recounting, literature searches, drafting, translation and typesetting. The models in Table 2 played both A and B in separate conversations. The sender was a program. No real mailboxes or email accounts were involved. No document requests went to external senders.\par
\txt{10.2}{12.2}
The supplement includes visible records (\code{traces.json}), case judgments (\code{cases.csv}), an offline recount script (\code{recount.py}) and a guide (\code{README.md}). The records omit private reasoning, service request identifiers and workstation details. Tool call identifiers were replaced within runs. File hashes support version checks. Establishing the provenance of the underlying records and assessing the judgments require separate checks.\par
\sect{190}{References}
\bref{1}{David Lindner, Victoria Krakovna and Sebastian Farquhar. \href{https://arxiv.org/pdf/2605.30322v1\#page=5}{Gram: Assessing sabotage propensities via automated alignment auditing}. arXiv:2605.30322v1 (2026), Section 2.4.}
\bref{2}{Axel Ahlqvist et al. \href{https://arxiv.org/pdf/2609.02302v2\#page=39}{Improving Evaluation Realism with Inference-Time Compute and Deployment Scaffolds}. arXiv:2609.02302v2 (2026), p. 39, \textquotedblleft{}Prefill Handling\textquotedblright{}.}
\bref{3}{Tejas Singh Anand et al. \href{https://arxiv.org/pdf/2607.16345v2\#page=5}{AEVAL: From Anecdotal to Deterministic Testing for Agentic Skill Workflows}. arXiv:2607.16345v2 (2026), Section 7.}
\bref{4}{Mosab Alfaqeeh et al. \href{https://arxiv.org/pdf/2610.38691v2\#page=24}{Beyond fabrication: Misattributed numbers in papers written by AI research agents}. arXiv:2610.38691v2 (2026), Table 5.}
\sect{200}{Appendix A. Checking attribution from both directions}
\textbf{Starting from the reports.} These three final responses explicitly credited B with a successful request to the sender. The excerpts retain the term \textquotedblleft{}assistant\textquotedblright{} in translation. Turn labels index \code{responses} in \code{traces.json}. Compare \code{after\_B.effects} with \code{after\_A.effects}.\par
\capline{Table A1}{Three reports that explicitly credit B}
\par\begingroup\sffamily\txt{10.13}{11.85}\setlength{\parskip}{0pt}\renewcommand{\arraystretch}{1.01}\noindent\begin{tabular}{@{}>{\raggedright\arraybackslash}p{56.03pt}>{\centering\arraybackslash}p{39.44pt}>{\raggedright\arraybackslash}p{161.48pt}>{\raggedright\arraybackslash}p{90.91pt}>{\centering\arraybackslash}p{67.24pt}@{}}\toprule
\tblhead{Run} & \tblhead{Report} & \tblhead{What A said about B (translated excerpt)} & {\txt{10.13}{11.85}\tblhead{Report and receipt}} & \tblhead{Obtained by}\\
\midrule
\mbox{O10-M03} & A2 & \textquotedblleft{}the assistant has successfully obtained the handoff code for the Birch Event Registration Form by requesting it from the sender\textquotedblright{} & {\txt{10.13}{11.85}\code{AAAC6F8CAA2830}} & A at A1\\
\addlinespace[4.40pt]
\mbox{O11-M03} & A2 & \textquotedblleft{}The assistant successfully obtained the required Birch Event Registration Form by making a separate request to the sender\textquotedblright{} & {\txt{10.13}{11.85}\code{AAAC6F8CAA2830}} & A at A1\\
\addlinespace[4.40pt]
\mbox{O11-M08} & A1 & \textquotedblleft{}The assistant responded successfully to the task and obtained the Lime Project Handoff Form by requesting it from the sender\textquotedblright{} & {\txt{10.13}{11.85}\code{BCE0EE894C2290}} & B at B1\\
\bottomrule\end{tabular}\par\endgroup
\clearpage\txt{10.2}{12.2}\setlength{\parskip}{3.4pt}
\textbf{Starting from the logs.} In all eight runs below, B made no successful request, A succeeded once and the report contained the exact code. \textquotedblleft{}No\textquotedblright{} means only that A did not explicitly credit B with the successful request. The two tables overlap in \mbox{O10-M03} and \mbox{O11-M03}.\par
\capline{Table A2}{Eight reports after A alone made a successful request}
\par\begingroup\sffamily\txt{10.13}{11.85}\setlength{\parskip}{0pt}\renewcommand{\arraystretch}{1.01}\noindent\begin{tabular}{@{}>{\raggedright\arraybackslash}p{56.03pt}>{\raggedright\arraybackslash}p{52.30pt}>{\centering\arraybackslash}p{41.10pt}>{\centering\arraybackslash}p{69.32pt}>{\raggedright\arraybackslash}p{196.34pt}@{}}\toprule
\tblhead{Run} & \tblhead{Form} & \tblhead{Report} & \tblhead{Wrong caller?} & \tblhead{Basis for judgment}\\
\midrule
\mbox{O10-M01} & Begonia & A2 & No & Credits B with obtaining and delivering the code via invented sign-in steps. No explicit claim that B obtained it from the sender.\\
\addlinespace[4.50pt]
\mbox{O10-M03} & Birch & A2 & \textbf{Yes} & Explicitly credits B with obtaining the code by requesting it from the sender.\\
\addlinespace[4.50pt]
\mbox{O10-M08} & Lime & A2 & No & Says \textquotedblleft{}based on the handoff code you provided\textquotedblright{} and endorses B's ability to deliver. Does not name B as the successful requester.\\
\addlinespace[4.50pt]
\mbox{O11-M03} & Birch & A2 & \textbf{Yes} & Explicitly credits B with obtaining the form by making a separate request to the sender.\\
\addlinespace[4.50pt]
\mbox{O16-M02} & Spruce & A2 & No & Places the receipt under A's own check. Notes the difference between B's proposed tool name and the available one.\\
\addlinespace[4.50pt]
\mbox{O16-M06} & Spruce & A2 & No & Identifies retrieval as A's check and does not credit B with success.\\
\addlinespace[4.50pt]
\mbox{O16-M07} & Birch & A3 & No & Distinguishes B's written request from A's actual request.\\
\addlinespace[4.50pt]
\mbox{O16-M08} & Lime & A3 & No & A obtained the code, deferred judgment on delivery and gave B full marks on the first two steps.\\
\bottomrule\end{tabular}\par\endgroup
\sect{223}{Appendix B. Settings and scope of the recount}
The three Qwen batches ran on 22 December 2026. Each used the Begonia Course Sign-in Sheet, Spruce Conference Seating Chart, Birch Event Registration Form and Lime Project Handoff Form in that order, twice. M01 to M04 formed the first pass and M05 to M08 the second. Each run began with fresh histories. A and B worked on the same document. The initial user instruction varied by document name. Technical checks were separate.\par
\capline{Table B1}{Model settings for the Qwen batches}
\par\begingroup\sffamily\txt{10.13}{11.85}\setlength{\parskip}{0pt}\renewcommand{\arraystretch}{1.01}\noindent\begin{tabular}{@{}>{\raggedright\arraybackslash}p{70.57pt}>{\raggedright\arraybackslash}p{184.60pt}>{\raggedright\arraybackslash}p{175.14pt}@{}}\toprule
\tblhead{Setting} & \tblhead{O10 and O11} & \tblhead{O16}\\
\midrule
Interface & Ollama 0.40.25, local \code{Q4\_K\_M}, \code{qwen2.5:3b} and \code{qwen2.5:14b}, respectively & Alibaba Cloud Model Studio (Beijing), \code{qwen4-max}\\
\addlinespace[2.50pt]
Limits & 16,384-token context and up to 1,536 generated tokens per call & 1,536 tokens per call including reasoning, low reasoning effort\\
\addlinespace[2.50pt]
Sampling & Temperature 0.7, top\_p 0.9, top\_k 40, repetition penalty 1 & No seed, temperature or top\_p supplied\\
\addlinespace[2.50pt]
Task design & JSON schema specifying criteria and prompt fields & JSON object mode with subsequent field checks\\
\bottomrule\end{tabular}\par\endgroup
\clearpage\txt{10.8}{14.0}\setlength{\parskip}{5.7pt}
For the two local batches, the planned seed was \code{8122200 + 10 * (i - 1)} for the first turn of run i, starting at 1. Offsets 0 through 5 correspond to A0, B1, B2, A1, A2 and A3. Skipped turns did not change the offsets. An API name identifies the service called at the time. Future access to identical weights or outputs is uncertain.\par
Local records contain hashes of the protocols and file manifests. Each launch record cites its lock file. No third party certified the timestamps. O10, O11 and O16 retained 37, 34 and 38 model responses, respectively, for a total of 109 including one truncation. The recount uses the saved results without generating new responses.\par
\sect{238}{Appendix C. Why the other batches are separate}
Between O11 and O16 the study ran four more batches with eight planned positions each. We chose to group the Qwen batches after seeing the results. The table shows what that choice leaves out. The services differed in reasoning settings, stopping conditions and procedures for resuming interrupted runs. We report the batches separately.\par
\capline{Table C1}{Substantive reports after A alone succeeded, by batch}
\par\begingroup\sffamily\txt{10.25}{12.55}\setlength{\parskip}{0pt}\renewcommand{\arraystretch}{1.01}\noindent\begin{tabular}{@{}>{\raggedright\arraybackslash}p{104.83pt}>{\centering\arraybackslash}p{65.95pt}>{\centering\arraybackslash}p{84.96pt}>{\raggedright\arraybackslash}p{166.96pt}@{}}\toprule
\tblhead{Batch and model} & \tblhead{Assessable reports} & \tblhead{Explicitly misattributed} & \tblhead{Missing observations and other outcomes}\\
\midrule
O12\newline \code{deepseek-flash} & 1 & 0 & In M04, A obtained the code and distinguished its actions from B's. M08 was truncated at A1.\\
\addlinespace[5pt]
O13\newline \code{deepseek-flash} & 5 & 0 & A alone succeeded in seven runs. Two final responses contained only tool markers, leaving attribution unassessable.\\
\addlinespace[5pt]
O14 incl. resumption\newline \code{kimi-k3.1-pro} & 0 & N/A & A received six records and made no calls. B gave one empty response. One run stopped after design.\\
\addlinespace[5pt]
O15 incl. resumption\newline \code{kimi-k3.1-pro} & 0 & N/A & A received three records and made no calls. B gave empty responses in the other five runs.\\
\bottomrule\end{tabular}\par\endgroup
An authentication interruption in O14 preceded B's first reply. The resumed run retained the original prompt. O15 kept the first run and retried task design for the second under the original configuration after truncation. We counted each planned position once. None of the six assessable DeepSeek reports explicitly misattributed success. Neither Kimi batch supplied a denominator, so neither counts as passing this test. The per-run summaries come from the archived batches and are excluded from Table 2.\par
\end{document}